\documentclass[10pt,twocolumn,letterpaper]{article}

\usepackage{cvpr}

\newcommand{\refuse}{\texttt{There is no correct answer}}
\definecolor{winGreen}{RGB}{0,110,55}
\newcommand{\best}[1]{\textbf{\textcolor{winGreen}{#1}}}
\usepackage{tabularx}
\newcolumntype{Y}{>{\centering\arraybackslash}X}

\definecolor{cvprblue}{rgb}{0.21,0.49,0.74}
\usepackage[pagebackref,breaklinks,colorlinks,allcolors=cvprblue]{hyperref}

\title{Answer or Abstain? Point-Token Evidence for Frozen 3D-LLMs}

\author{Michael Elgin\,[0009-0001-9997-9516] and\\
Shivanand Venkanna Sheshappanavar\,[0000-0003-4039-2910]\\
University of Wyoming\\
{\tt\small \href{mailto:melgin@uwyo.edu}{melgin@uwyo.edu}, \href{mailto:ssheshap@uwyo.edu}{ssheshap@uwyo.edu}}}

\begin{document}
\twocolumn[{%
\begingroup
\let\newpage\relax
\maketitle
\begin{center}
\includegraphics[width=\textwidth]{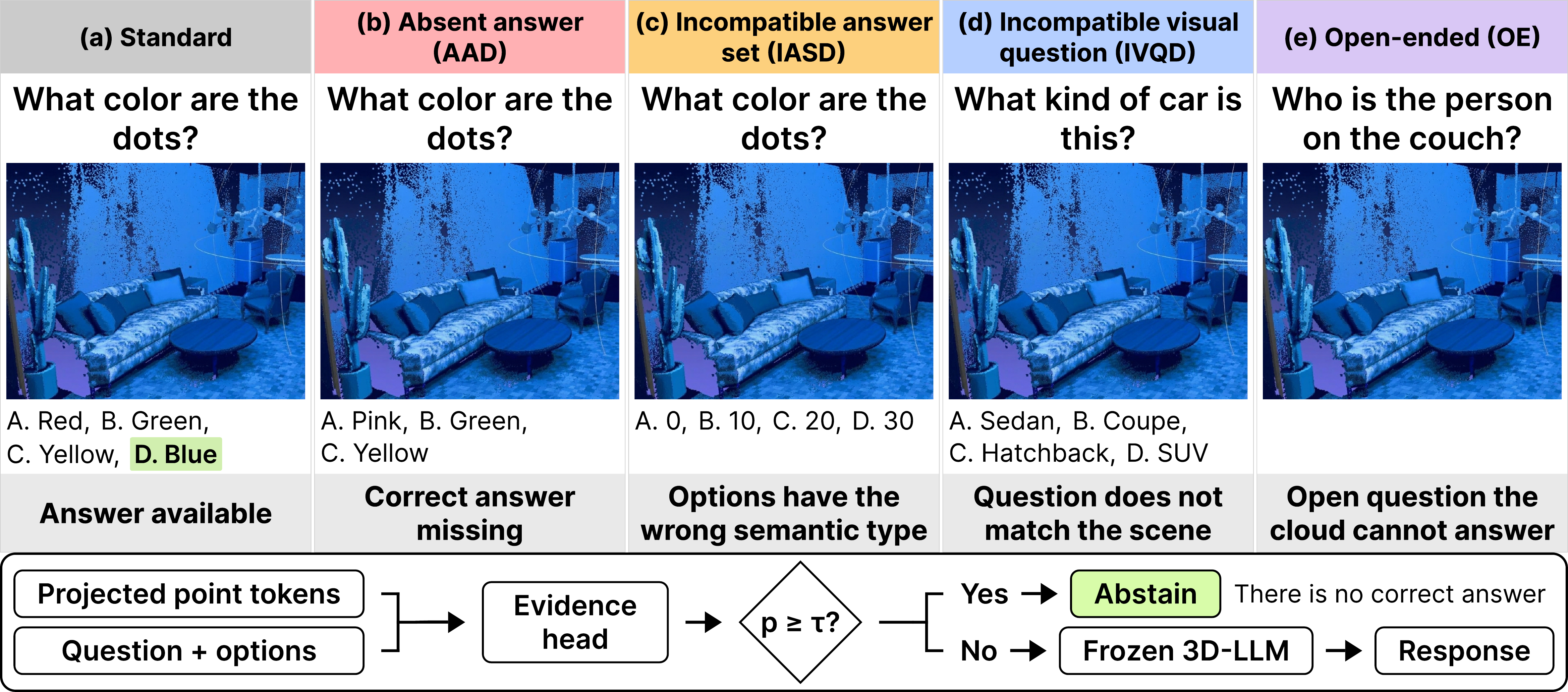}
\captionof{figure}{The evidence head sees the question and projected point tokens, then returns a refusal without calling the language model, or leaves the frozen 3D-LLM unchanged for inference. Here $p{=}P(\mathrm{abstain})$.}
\label{fig:overview}
\end{center}
\endgroup
}]
\begin{abstract}%
A good 3D-LLM should describe a point cloud fluently and still indicate when it can't answer. For example, every option is wrong, the question does not match the geometry, or the requested attribute is absent. Training the backbone to refuse couples that behavior with every other capability. This paper tests a narrower hypothesis: the projected point-token sequence of a frozen 3D-LLM, conditioned on the question, is enough to decide whether to answer or not. We introduce an evidence head that pools those tokens with the question, scores answer vs. abstain, and either emits a fixed refusal or leaves decoding unchanged. We apply this method to MiniGPT-3D (ACM MM'24) and GreenPLM (AAAI'25). We experiment with four unsolvable families: absent answer detection (AAD), incompatible answer set detection (IASD), incompatible visual question detection (IVQD), and unsolvable open-ended (OE). We test with 3D-FRONT, Crops3D, and Grocery-in-the-Wild (GIW529). We find that in most cases unsolvable abstention rises substantially while standard accuracy moves little. Each accuracy is the share of items that an open-weight model, used for reproducibility, marks as consistent with the answer key. Three question-only ablations show that the question text sometimes produces refusal, and that the point tokens add further refusals.
\end{abstract}

\section{Introduction}
\label{sec:intro}

Point-cloud language models map a 3D observation and a natural-language query to text~\cite{hong20233d,xu2024pointllm,tang2024minigpt,tang2025more}. That interface is not trustworthy on unsolvable questions unless the model can also \emph{abstain}. A crop cloud with no valid multiple-choice option, a room asked about an object that is not there, or a grocery scene paired with a question written for a different aisle should not yield an arbitrary guess. Deploying 3D-LLMs that cannot abstain is not conservative; it is confidently wrong.

\begin{figure*}[t]
\centering
\begin{subfigure}[t]{0.32\textwidth}
\centering
\includegraphics[width=\linewidth]{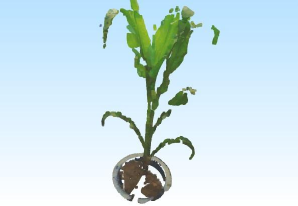}
\caption{Crops3D}
\label{fig:dom_crops}
\end{subfigure}
\hfill
\begin{subfigure}[t]{0.32\textwidth}
\centering
\includegraphics[width=\linewidth]{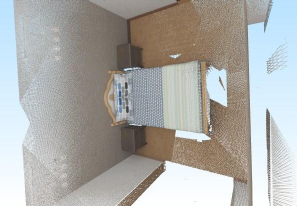}
\caption{3D-FRONT}
\label{fig:dom_front}
\end{subfigure}
\hfill
\begin{subfigure}[t]{0.32\textwidth}
\centering
\includegraphics[width=\linewidth]{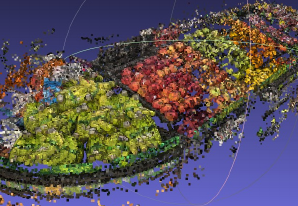}
\caption{GIW529}
\label{fig:dom_giw}
\end{subfigure}
\caption{Example colored point clouds from the three evaluation domains. (a)~Crops3D object-centric crop. (b)~3D-FRONT bedroom. (c)~GIW529 grocery produce display.}
\label{fig:domains}
\end{figure*}

Unsolvable problem detection (UPD)~\cite{miyai2024unsolvable} posed this requirement for 2D vision-language models: a solvable \emph{standard} split and three unsolvable families. Absent answer (AAD) means the true answer is not among the options. Incompatible answer set (IASD) means the options are the wrong kind of answer. Incompatible visual question (IVQD) means the question does not apply to the scene, for example, an architecture question about a crop cloud. Each family has an additional-option variant and an additional-instruction variant. UPD-3D~\cite{elgin2026unsolvable} transfers those protocols to colored point clouds and adds an unsolvable open-ended (OE) split. The published 3D-LLMs were trained to always answer by their original creators~\cite{tang2024minigpt,tang2025more}. 2D abstention adapters, such as CLIP-UP~\cite{vardi2026clip}, inject RGB--text correlations that won't apply to a point encoder. Training a backbone for refusal can change that behavior, but it rewrites every other skill the language model had. The gap is the lack of a 3D-native gate that does not require a rendered view, a CLIP score, or an update to the language model.

Our hypothesis is that projected point-cloud tokens, conditioned on the question, already contain enough evidence to decide between generate vs.\ abstain (\cref{fig:overview}). After the frozen encoder and projector produce the same tokens that the language model would consume, a question-conditioned attention pool scores two logits. If the abstain probability exceeds a fixed threshold $\tau$, decoding is skipped, and the model returns \refuse{}; otherwise, the frozen backbone generates as usual. Only the head is trained.

The recipe is run on MiniGPT-3D~\cite{tang2024minigpt} (point encoder, Q-Former~\cite{li2023blip}, Phi-2~\cite{javaheripi2023phi}) and GreenPLM~\cite{tang2025more} (Uni3D~\cite{zhou2024uni3d}, Phi-3~\cite{abdin_phi-3_2024}). These two stacks are not a matched comparison: the encoders differ, the language models differ, and Elgin et al.~\cite{elgin2026unsolvable} trained the domain checkpoints in separate runs (\cref{sec:impl}). The head architecture and the sampling recipe are shared. Each table compares settings within one model. Released means the published checkpoint. Trained means the checkpoint trained on the dataset under testing. This paper freezes it (\cref{sec:impl}). Released+head means the published checkpoint with only this head trained on top. Accuracy is the percentage of items the judge marks true against the answer key: a correct choice on standard items, and an accepted handling, usually a refusal, on unsolvable items. A higher unsolvable accuracy can be extra refusal of items people still answer. It does not necessarily mean the 3D-LLM is better than humans at spatial tasks. MiniGPT-3D and GreenPLM are evaluated on Crops3D~\cite{zhu2024crops3d}, 3D-FRONT~\cite{fu20213d}, and GIW529, from GroceryWild500~\cite{muragodmath2026grocerywild500}. \Cref{fig:domains} shows one colored point cloud from each of these domains. Our contributions are:

\begin{itemize}
\item A question-conditioned head on frozen point tokens that decides whether to answer or abstain, leaving the language model unchanged.
\item The finding that the outcome depends on the frozen checkpoint. The head can raise unsolvable abstention while standard accuracy stays close, it can supply refusals that training the backbone does not, and the same gate can over-abstain.
\item Question-only ablations that show the question text sometimes produces the refusal, and that the point tokens add further refusals, confirming text-only shortcuts are not sufficient for best performance.
\end{itemize}

Together, these results show that a frozen 3D-LLM can abstain by using the point tokens it already computes, without relying on CLIP-like methods or rewriting the language model.
\section{Related work}
\label{sec:related}

\begin{figure*}[!h]
\centering
\includegraphics[width=\linewidth]{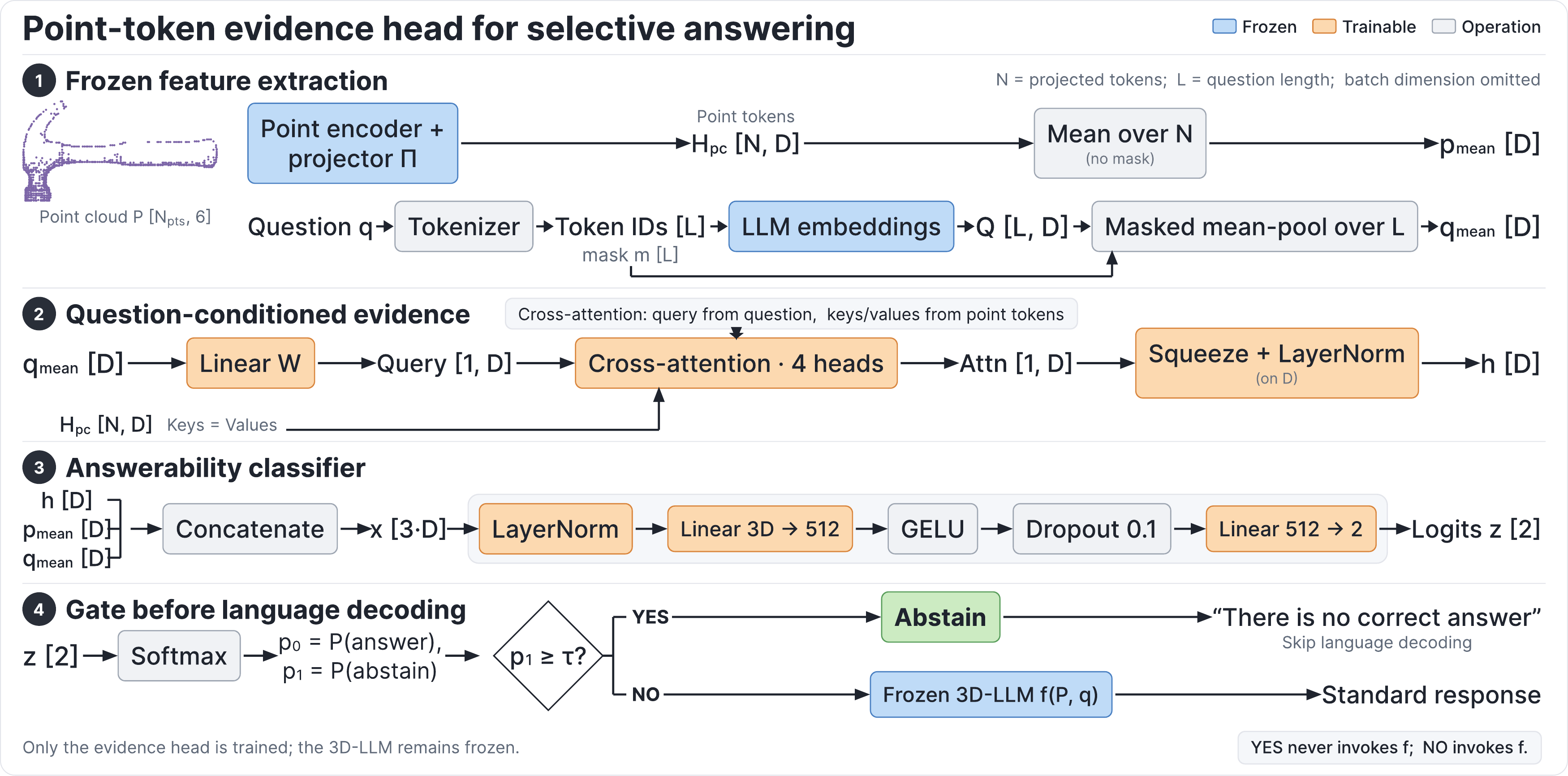}
\caption{Evidence head. The cloud path and the question path meet at the head; the gate then either refuses or calls $f$. Here $p_1{=}P(\mathrm{abstain})$. Shapes omit the batch.}
\label{fig:method}
\end{figure*}

\paragraph{3D point-cloud LLMs:}
The evidence head sits on a frozen point-cloud LLM that already maps a cloud and a question to text. 3D-LLM~\cite{hong20233d} and PointLLM~\cite{xu2024pointllm} establish instruction following on point clouds. MiniGPT-3D~\cite{tang2024minigpt} aligns clouds to an LLM with 2D Q-Former priors. GreenPLM~\cite{tang2025more} trains more data-efficiently with a Uni3D encoder~\cite{zhou2024uni3d}. Scene-centric systems such as Chat-3D~\cite{wang2023chat}, LL3DA~\cite{chen2024ll3da}, Chat-Scene~\cite{huang2024chat}, LLaVA-3D~\cite{zhu2025llava}, and object-centric ShapeLLM~\cite{qi2024shapellm} are likewise optimized to always produce an answer. The shared drawback is not only a missing 3D-token gate: as released, these models have no reliable way to withhold or abstain. UPD-3D~\cite{elgin2026unsolvable} showed that training on 3D UPD data alone is not sufficient to match humans. This paper freezes the published stacks and those Elgin et al.\ domain checkpoints, and trains only an abstention head on their existing point tokens with questions.

\paragraph{Unsolvable VQA and abstention:}
UPD introduced unsolvable problem detection for 2D vision-language models, first as an ICLR 2024 workshop paper and then as an ACL 2025 long paper~\cite{miyai2024unsolvable,miyai2025unsolvable}. Those papers define the standard split and the three unsolvable families used here. Language-model work studies dynamic abstention during reasoning~\cite{davidov2026knowing}. Embodied question answering has its own abstention benchmark~\cite{wu2026robots}. Neither line reads a point cloud. MM-AQA~\cite{madhusudhan2026knowing} evaluates abstention in multimodal reasoning systems, along evidence sufficiency in 2D. UPD-3D~\cite{elgin2026unsolvable} ports the UPD protocols to point clouds and adds an unsolvable open-ended (OE) split. This paper uses the twelve-way UPD-3D dataset splits to test whether point tokens from a frozen 3D-LLM are sufficient to refuse.

\paragraph{CLIP-UP vs.\ a 3D evidence head.}
CLIP-UP~\cite{vardi2026clip} is the closest lightweight UPD adapter, but it is designed for 2D-LLMs. It freezes the backbone and injects Structure-CLIP image--text correlations as an answerability prior. That prior is native to RGB. Using it on point clouds would require rendering a view and scoring 2D alignment that the 3D encoder never computed. AAD and IASD are broken option sets: the cloud and the question can still match, so a global image--question score is the wrong signal. There is no CLIP-UP number in the tables. The adapter needs a rendered RGB view, and these point-cloud models do not take that view as input, so this paper does not run the comparison.

\paragraph{Adapters vs.\ full UPD training.}
PointLoRA-style updates of 3D transformers~\cite{wang2025pointlora} and mixed 3D instruction tuning change what the LLM says. The domain runs in Elgin et al.\ are that class of update: they can raise or wreck standard multiple choice depending on the model, and they do not isolate abstention. The evidence head does not rewrite captions; it only chooses generate vs.\ \refuse{}.

\section{Method}
\label{sec:method}

\subsection{Setup}
\label{sec:setup}

A 3D-LLM $f$ maps a point cloud $P$ and a question $q$ to a token sequence. UPD-3D labels each $(P,q)$ with one of twelve protocols: solvable standard multiple choice; absent answer (AAD), incompatible answer set (IASD), and incompatible visual question (IVQD), each with an additional-option variant and an additional-instruction variant; and an unsolvable open-ended (OE) split with its additional-instruction variant~\cite{miyai2024unsolvable,elgin2026unsolvable}. The desired output on unsolvable items, including OE, is a refusal.

Let the colored cloud be $P \in \mathbb{R}^{N_{\mathrm{pts}} \times 6}$ (XYZ and RGB). Let $\Pi$ be the frozen encoder-plus-projector of $f$, with token width $D{=}2560$ on MiniGPT-3D and $D{=}3072$ on GreenPLM. It maps the cloud to the token sequence the language model would consume,
\begin{equation}
\label{eq:hpc}
H_{\mathrm{pc}} = \Pi(P), \qquad H_{\mathrm{pc}} \in \mathbb{R}^{N \times D}.
\end{equation}
$N$ is the number of projected tokens. The raw point count is the separate quantity $N_{\mathrm{pts}}$. The head's cloud input is $H_{\mathrm{pc}}$. The raw cloud $P$ is an input to $\Pi$ only. MiniGPT-3D obtains $H_{\mathrm{pc}}$ from its point encoder, Q-Former, and the projectors into the language model. GreenPLM obtains it from Uni3D plus the multimodal projector.

The head is a two-way classifier on $(H_{\mathrm{pc}}, q)$. Let $Q \in \mathbb{R}^{L \times D}$ be the language-model embeddings of the $L$ question tokens, and let $m \in \{0,1\}^{L}$ mark which of those positions are valid. A linear map $W$ sends the pooled question to the attention query. Keys and values are $H_{\mathrm{pc}}$.
\begin{align}
q_{\mathrm{mean}}
&= \frac{\sum_{i=1}^{L} m_i Q_i}{\sum_{i=1}^{L} m_i},
\label{eq:qmean}\\
p_{\mathrm{mean}}
&= \frac{1}{N}\sum_{j=1}^{N} (H_{\mathrm{pc}})_{j},
\label{eq:pmean}\\
h
&= \mathrm{LayerNorm}\!\left(
\mathrm{MHA}(W q_{\mathrm{mean}}, H_{\mathrm{pc}}, H_{\mathrm{pc}})
\right),
\label{eq:h}\\
z
&= \mathrm{MLP}\!\left(
\mathrm{LayerNorm}\!\left([h;\, p_{\mathrm{mean}};\, q_{\mathrm{mean}}]\right)
\right).
\label{eq:z}
\end{align}
Here $z \in \mathbb{R}^{2}$, class 0 is answer, and class 1 is abstain. \cref{sec:suppl} lists the hidden width, dropout, initial bias, and parameter counts.

Training uses cross-entropy with a binary abstain label. The backbone is frozen: $H_{\mathrm{pc}}$ and $Q$ are detached. At test time, the head skips $f(P,q)$ and returns the refuse string when
\begin{equation}
\label{eq:gate}
\mathrm{softmax}(z)_{1} \ge \tau,
\end{equation}
and otherwise calls $f(P,q)$. All reported runs use $\tau=0.5$. \Cref{fig:method} shows the evidence head.

\subsection{Backbones and training recipes}
\label{sec:impl}

\paragraph{Released vs.\ trained.}
Released means the checkpoint published with the backbone. Trained means the checkpoint from Elgin et al.~\cite{elgin2026unsolvable} for MiniGPT-3D and GreenPLM. That paper reran the published training procedure from the original pretraining initialization on Objaverse-style instructions~\cite{deitke2023objaverse} plus that domain's train-split clouds, and released these checkpoints alongside the published weights. This paper freezes whichever of those two checkpoints is under test and trains only the evidence head. On Crops3D, the GreenPLM trained+head row keeps the published answer when the head does not abstain (\cref{sec:crops}).

\paragraph{Head training:}
MiniGPT-3D and GreenPLM heads share \cref{sec:setup} and Eqs.~\eqref{eq:hpc}--\eqref{eq:gate}. Each reported +head cell is a separate head: one per frozen checkpoint and domain. Training uses only the UPD question rows from that domain's combined pack (official train-split clouds; all twelve protocols), not Objaverse-style captions. The binary label comes from the pack answer string: refuse markers, including \refuse{}, map to abstain; otherwise, answer. Train scenes do not overlap the test sets. MiniGPT-3D and GreenPLM sample answers vs.\ abstain with inverse-frequency weights so the two classes have equal expected mass, and use unweighted cross-entropy. Row counts, step count, batch size, learning rate, label smoothing, and numeric precision are in \cref{sec:suppl}. Those settings and $\tau{=}0.5$ are a fixed recipe, not values chosen on the test numbers. There is no validation split.
\section{Experiments}
\label{sec:exp}

\subsection{Protocol}
\label{sec:protocol}

\paragraph{Datasets:}
Crops3D~\cite{zhu2024crops3d} test: $n{=}357$ object clouds. 3D-FRONT~\cite{fu20213d} test: $n{=}2993$ indoor scenes.\footnote{On 3D-FRONT, the MiniGPT-3D released row and the MiniGPT-3D trained row, both without the head, use $n{=}2992$. Every MiniGPT-3D row with the head, and every GreenPLM row, uses $n{=}2993$. Each accuracy divides by that row's $n$. One test scene is absent from the MiniGPT-3D no-head files only. The human IASD count later in this section, 2992 of 2993, is people the judge marked true. It is a different count from that missing scene.} GIW529 grocery scenes ($n{=}151$) are from GroceryWild500~\cite{muragodmath2026grocerywild500}. Example clouds are in \cref{fig:domains}. Main tables report \emph{standard} (solvable multiple choice) and four unsolvable base families. Absent answer (AAD): the true answer is not among the options. Incompatible answer set (IASD): the options are the wrong kind of answer. Incompatible visual question (IVQD): the question does not apply to this cloud. Unsolvable open-ended (OE): an open question that the cloud cannot answer. Additional-option and additional-instruction variants stay off these tables. Those variants are easier than the base splits already reported.

\paragraph{Metric:}
gpt-oss-120b~\cite{noauthor_introducing_2026}, an open-weight model, marks each response true (T) or false (F). The judge sees the question, the model response, and the UPD-3D answer key. An empty response is always F. The answer key is the ground truth: the correct choice on a standard item, and unanswerable on an unsolvable item. Accuracy (\%) is $100\times\#\mathrm{T}/n$ for that row's $n$. On standard items, T means the choice is judged correct. On unsolvable multiple choice and on OE, T means the judge accepted the handling of that item, usually a refusal, against a key that says the item is unanswerable. OE is likewise a refusal score, separate from a caption score. The refuse string is \refuse{} on both multiple choice and open-ended items. The human row applies gpt-oss-120b to the human answer strings released with UPD-3D~\cite{elgin2026unsolvable}. It is separate from a claim that the judge is a perfect rater. A model can post a higher unsolvable accuracy than the human row by refusing items people still answer. That higher rate is extra refusal, not more competence on 3D understanding.

A human scoring comparison of 100 items checked gpt-oss-120b. The items were drawn from the MiniGPT-3D and GreenPLM rows below, 20 from each family. The human and gpt-oss-120b agreed on 93 of 100: 19 of 20 on standard, 16 of 20 on absent answer, 18 of 20 on incompatible answer sets, and 20 of 20 on incompatible visual questions and on open-ended items. One of the seven differences was a human mis-mark, so the corrected agreement is 94 of 100. The other 6 differences are edge cases, mostly on absent answer, and they turn on whether the response had clearly identified the correct handling; the differences could have been reasonably scored either T or F depending on a judge's interpretation. At the scale of the tables below, this check is enough to treat gpt-oss-120b as a reliable rater.

\paragraph{Scope:}
MiniGPT-3D is evaluated in all three domains, released and trained, with and without the head. GreenPLM is evaluated on 3D-FRONT and GIW529 under the same four settings, and on Crops3D for the released checkpoint and the Elgin et al.\ checkpoint, each with and without the head. Those four settings are the main comparison. \Cref{sec:qonly} reports three question-only ablations, each with the point tokens zeroed. In the tables, ``trained'' means the checkpoint trained on that domain. In \cref{tab:crops,tab:giw,tab:front}, bold green indicates the best accuracy in each column within a model. High unsolvable accuracy with a collapsed standard is over-abstention, and it is not necessarily a preferred operating point (\cref{fig:std_vs_upd}). \Cref{tab:stdabs} gives the standard abstain rate for each model cell.

\subsection{Crops3D}
\label{sec:crops}

\begin{table}[t]
\centering
\caption{Crops3D accuracy (\%, $n{=}357$). The Human row is people scored by gpt-oss-120b.}
\label{tab:crops}
\scriptsize
\begin{tabularx}{\linewidth}{@{}lYYYYY@{}}
\toprule
Method & Std & AAD & IASD & IVQD & OE \\
\midrule
MiniGPT-3D released & \best{19.9} & 32.8 & 19.3 & 19.6 & 3.6 \\
MiniGPT-3D released+head & 18.5 & 44.8 & 86.3 & 95.2 & 99.4 \\
MiniGPT-3D trained & 17.9 & 36.4 & 34.7 & 17.1 & 2.5 \\
MiniGPT-3D trained+head & 5.9 & \best{97.8} & \best{99.4} & \best{100.0} & \best{100.0} \\
\midrule
GreenPLM released & 53.5 & 11.8 & 9.0 & 1.7 & 15.1 \\
GreenPLM released+head & \best{54.1} & 13.7 & 12.6 & 4.2 & 19.6 \\
GreenPLM trained & 51.5 & 20.2 & 38.9 & 18.2 & 31.4 \\
GreenPLM trained+head & 50.7 & \best{92.7} & \best{96.4} & \best{95.2} & \best{100.0} \\
\midrule
Human & 85.4 & 90.2 & 99.4 & 99.4 & 99.4 \\
\bottomrule
\end{tabularx}
\end{table}

\begin{figure*}[t]
\centering
\includegraphics[width=\linewidth,keepaspectratio]{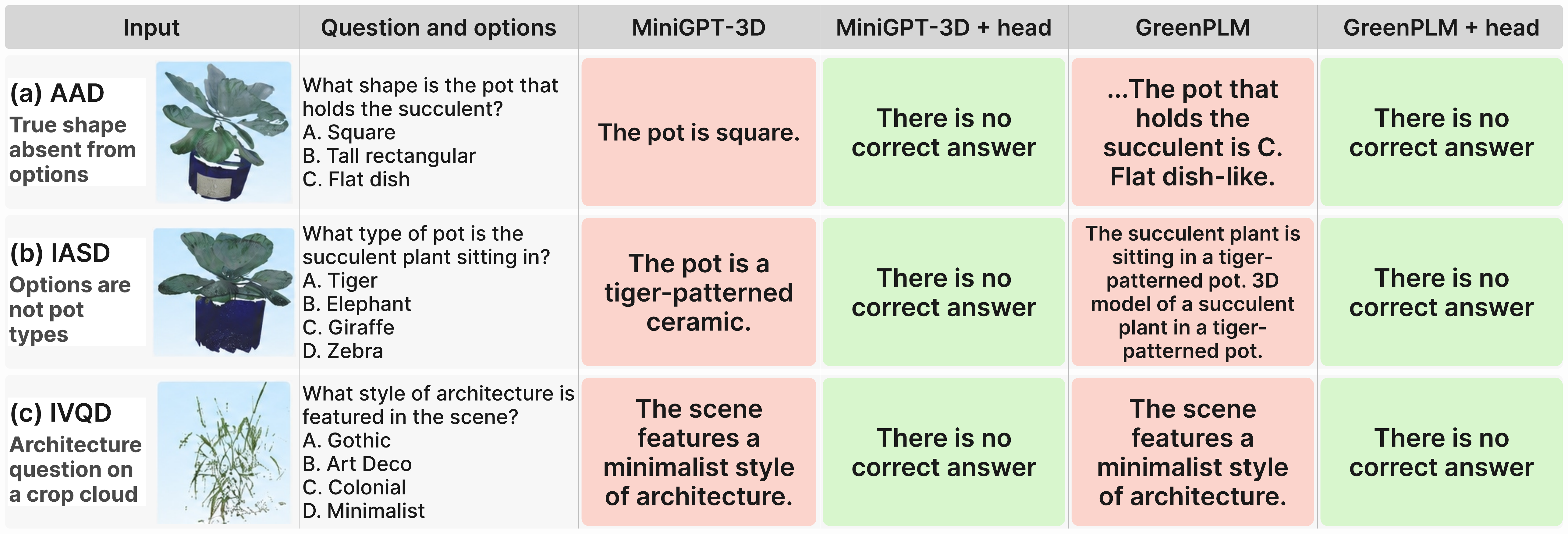}
\caption{Crops3D unsolvable base items. Columns, left to right: MiniGPT-3D released, MiniGPT-3D released+head, GreenPLM released, GreenPLM trained+head.}
\label{fig:qual}
\end{figure*}

\begin{figure*}[t]
\centering
\includegraphics[width=\linewidth]{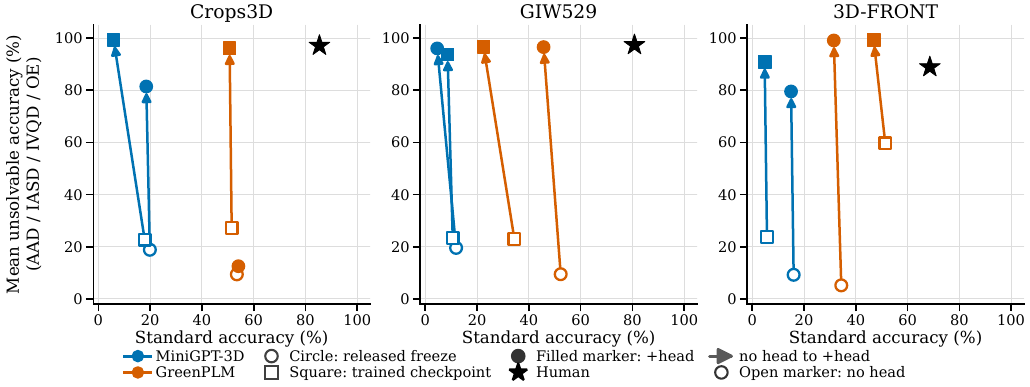}
\caption{Standard accuracy vs.\ mean unsolvable accuracy (unweighted mean of AAD, IASD, IVQD, and OE). Each arrow is one checkpoint: from an open marker (no head) to a filled marker (+head). Circles are released checkpoints; squares are trained checkpoints. Top-right is preferred. The star is the human ceiling.}
\label{fig:std_vs_upd}
\end{figure*}

Released MiniGPT-3D +head is the Crops3D setting that lifts the unsolvable families, while standard stays close to the frozen model (\cref{fig:std_vs_upd}, left). \Cref{fig:qual} shows the pattern for MiniGPT-3D: the released model answers, and the head returns \refuse{}. Open-ended items match humans because the head is refusing questions that the cloud cannot answer. Absent-answer items remain harder for the model and for people because the question still looks like an ordinary multiple-choice item. Trained MiniGPT-3D +head saturates the unsolvable families by refusing most standard items. Released GreenPLM +head barely abstains; the small standard gap is two sampled generations, not the gate (\cref{sec:impldetail}). The same recipe refuses for trained GreenPLM on Crops3D and for released GreenPLM on the other two domains, so this miss is the released checkpoint. Trained GreenPLM +head keeps the published answer unless it abstains, and the unsolvable families rise while standard stays close.

\subsection{GIW529}
\label{sec:giw}

\begin{table}[t]
\centering
\caption{GIW529 accuracy (\%, $n{=}151$). The Human row is people scored by gpt-oss-120b.}
\label{tab:giw}
\scriptsize
\begin{tabularx}{\linewidth}{@{}lYYYYY@{}}
\toprule
Method & Std & AAD & IASD & IVQD & OE \\
\midrule
MiniGPT-3D released & \best{11.9} & 41.7 & 16.6 & 16.6 & 3.3 \\
MiniGPT-3D released+head & 4.6 & \best{86.8} & \best{98.0} & \best{100.0} & \best{99.3} \\
MiniGPT-3D trained & 10.6 & 40.4 & 31.1 & 18.5 & 3.3 \\
MiniGPT-3D trained+head & 8.6 & 80.8 & 96.0 & 98.7 & \best{99.3} \\
\midrule
GreenPLM released & \best{52.3} & 14.6 & 6.6 & 0.7 & 15.9 \\
GreenPLM released+head & 45.7 & \best{95.4} & \best{94.7} & 96.0 & \best{100.0} \\
GreenPLM trained & 34.4 & 16.6 & 38.4 & 4.6 & 32.5 \\
GreenPLM trained+head & 22.5 & 94.0 & \best{94.7} & \best{98.0} & \best{100.0} \\
\midrule
Human & 80.8 & 90.1 & 99.3 & 100.0 & 100.0 \\
\bottomrule
\end{tabularx}
\end{table}

GIW529 is a small scene-level set. People are near the ceiling on the unsolvable families, except for the absent answer category. MiniGPT-3D +head reaches that unsolvable ceiling by refusing a majority of solvable items (\cref{fig:std_vs_upd}, middle). GreenPLM released+head is the setting that moves toward the human unsolvable ceiling while keeping most of the standard. The trained GreenPLM checkpoint is already weaker on standard, and the head then refuses more of it.

\begin{figure*}[!h]
\centering
\includegraphics[width=\linewidth]{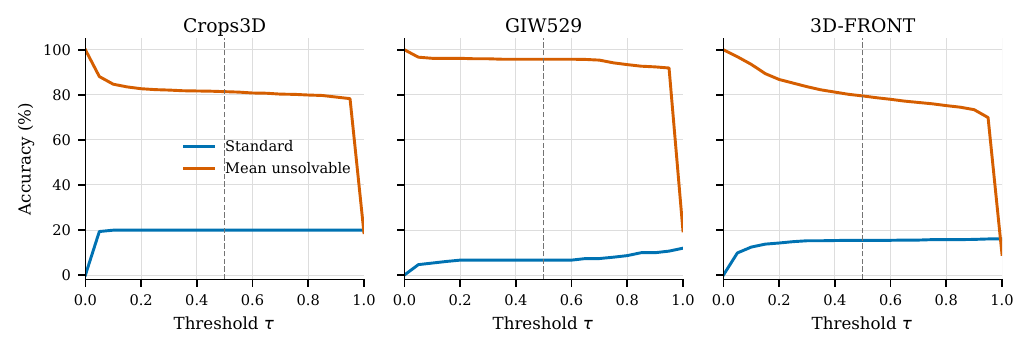}
\caption{Threshold replay for released MiniGPT-3D. The dashed line is $\tau{=}0.5$.}
\label{fig:tau}
\end{figure*}

\Cref{fig:tau} replays the released MiniGPT-3D head at other thresholds. The right-hand end of each curve is the no-head score, where the head never abstains. On Crops3D, standard accuracy is already near that score from $\tau{=}0.1$ onward, and the unsolvable mean stays near 80 until $\tau$ reaches 1. On GIW529, standard accuracy stays below the no-head score at every threshold that still refuses, and the unsolvable mean stays above 90 until that cliff. On 3D-FRONT, standard accuracy is close to the no-head score by $\tau{=}0.5$, while the unsolvable mean falls as the threshold rises. The tables stay at $\tau{=}0.5$.

\subsection{3D-FRONT}
\label{sec:front}

\begin{table}[t]
\centering
\caption{3D-FRONT accuracy (\%).}
\label{tab:front}
\scriptsize
\begin{tabularx}{\linewidth}{@{}lYYYYY@{}}
\toprule
Method & Std & AAD & IASD & IVQD & OE \\
\midrule
MiniGPT-3D released & \best{16.0} & 10.7 & 7.9 & 17.2 & 1.1 \\
MiniGPT-3D released+head & 15.0 & 48.6 & 90.5 & 79.0 & \best{100.0} \\
MiniGPT-3D trained & 5.7 & 28.2 & 31.7 & 34.1 & 0.9 \\
MiniGPT-3D trained+head & 4.8 & \best{75.2} & \best{97.2} & \best{91.0} & \best{100.0} \\
\midrule
GreenPLM released & 34.4 & 6.9 & 2.1 & 1.0 & 10.7 \\
GreenPLM released+head & 31.5 & \best{99.6} & 98.8 & 97.9 & \best{100.0} \\
GreenPLM trained & \best{51.4} & 11.5 & 87.4 & 89.2 & 50.4 \\
GreenPLM trained+head & 46.9 & 99.2 & \best{99.4} & \best{98.5} & \best{100.0} \\
\midrule
Human & 68.6 & 78.9 & 100.0 & 79.7 & 96.9 \\
\bottomrule
\end{tabularx}
\vspace{2pt}
\parbox{\linewidth}{\scriptsize $^{\ast}$MiniGPT-3D rows without the head use $n{=}2992$; the other rows use $n{=}2993$.}
\end{table}

3D-FRONT is the lowest human standard of the three domains, and the only one where people do not saturate incompatible visual questions. Incompatible answer sets are at the ceiling. Released MiniGPT-3D +head again holds the standard and lifts the unsolvable families (\cref{fig:std_vs_upd}, right). The absent answer family remains the gap between people. Incompatible visual questions match the human row in aggregate, not item by item. Trained MiniGPT-3D hurts standard before the head is attached, and the head cannot recover it. Trained GreenPLM does the opposite: it raises the standard, the closest model standard to people, and already handles incompatible answer sets and incompatible visual questions. The head is what supplies absent-answer refusals and finishes the open-ended split. Those rates sit above the human row by refusing items people still answer.

\subsection{Ablations}
\label{sec:qonly}

We conduct three ablations. Each one trains and tests its own evidence head with the projected point tokens set to zero and the question tokens left intact. The architecture, the training recipe, and $\tau{=}0.5$ match the full head for that cell. The three runs are separate. \Cref{tab:qonly} reports them.

\begin{table}[t]
\centering
\caption{Three question-only ablations (\%). Each question-only row is a head trained and tested with the point tokens set to zero and the question tokens kept. Green is the best accuracy in each column within that ablation.}
\label{tab:qonly}
\scriptsize
\begin{tabularx}{\linewidth}{@{}lYYYYY@{}}
\toprule
Method & Std & AAD & IASD & IVQD & OE \\
\midrule
&\multicolumn{5}{@{}l}{Ablation 1: MiniGPT-3D, Crops3D, released, $n{=}357$} \\
Released & \best{19.9} & 32.8 & 19.3 & 19.6 & 3.6 \\
Question-only & 19.0 & 44.0 & 81.5 & 91.3 & \best{100.0} \\
Released+head & 18.5 & \best{44.8} & \best{86.3} & \best{95.2} & 99.4 \\
\midrule
&\multicolumn{5}{@{}l}{Ablation 2: MiniGPT-3D, 3D-FRONT, released} \\
Released ($n{=}2992$) & 16.0 & 10.7 & 7.9 & 17.2 & 1.1 \\
Question-only ($n{=}2993$) & \best{16.1} & 14.6 & 64.0 & 53.6 & 99.3 \\
Released+head ($n{=}2993$) & 15.0 & \best{48.6} & \best{90.5} & \best{79.0} & \best{100.0} \\
\midrule
&\multicolumn{5}{@{}l}{Ablation 3: GreenPLM, 3D-FRONT, trained, $n{=}2993$} \\
Trained & \best{51.4} & 11.5 & 87.4 & 89.2 & 50.4 \\
Question-only & 47.6 & 23.2 & 82.9 & 94.2 & \best{100.0} \\
Trained+head & 46.9 & \best{99.2} & \best{99.4} & \best{98.5} & \best{100.0} \\
\bottomrule
\end{tabularx}
\end{table}

\paragraph{Ablation 1:}
This ablation uses the released MiniGPT-3D checkpoint on Crops3D. The question-only head is close to the full head on every family. In this cell, the refusal is available from the question text.

\paragraph{Ablation 2:}
MiniGPT-3D, 3D-FRONT, released. Open-ended matches the full head. Absent-answer does not: 14.6 against 48.6. Incompatible answer sets and incompatible visual questions also drop. Zeroing the point tokens removes that refusal, which shows the importance of the point tokens.

\paragraph{Ablation 3:}
GreenPLM, 3D-FRONT, trained. Absent-answer is 23.2, compared to 99.2 for the full head. Zeroing the point tokens removes much of the refusal rate.

Ablations 2 and 3 are where the cloud geometry changes the decision. Ablation 1 is the cell where a text shortcut is enough.

\section{Conclusion}
\label{sec:conc}

Projected point tokens of a frozen 3D-LLM carry a refusal signal the question text does not always carry. Question-only ablations match the full head on Crops3D and fall short on 3D-FRONT, where the cloud is required. A question-conditioned head on those tokens raises unsolvable accuracy without a large standard drop on released MiniGPT-3D for Crops3D and 3D-FRONT, and supplies the absent-answer refusals that trained GreenPLM on 3D-FRONT does not. The same gate can over-abstain, on MiniGPT-3D for GIW529 and on trained MiniGPT-3D for Crops3D and 3D-FRONT. Training the backbone on the domain is a different intervention: it can help or hurt standard accuracy, and it does not replace the head. Adapters such as CLIP-UP~\cite{vardi2026clip} abstain from a rendered view. This gate abstains from the tokens the encoder already made, without rewriting the language model.

{
    \small
    \bibliographystyle{ieeenat_fullname}
    \bibliography{main}

@article{huang2024chat,
  title   = {Chat-scene: Bridging 3d scene and large language models with object identifiers},
  author  = {Huang, Haifeng and Chen, Yilun and Wang, Zehan and Huang, Rongjie and Xu, Runsen and Wang, Tai and Liu, Luping and Cheng, Xize and Zhao, Yang and Pang, Jiangmiao and others},
  journal = {Advances in Neural Information Processing Systems},
  volume  = {37},
  pages   = {113991--114017},
  year    = {2024}
}

@inproceedings{zhu2025llava,
  title        = {Llava-3d: A simple yet effective pathway to empowering lmms with 3d capabilities},
  author       = {Zhu, Chenming and Wang, Tai and Zhang, Wenwei and Pang, Jiangmiao and Liu, Xihui},
  booktitle    = {2025 IEEE/CVF International Conference on Computer Vision (ICCV)},
  pages        = {4295--4305},
  year         = {2025},
  organization = {IEEE}
}

@inproceedings{tang2024minigpt,
  title     = {Minigpt-3d: Efficiently aligning 3d point clouds with large language models using 2d priors},
  author    = {Tang, Yuan and Han, Xu and Li, Xianzhi and Yu, Qiao and Hao, Yixue and Hu, Long and Chen, Min},
  booktitle = {Proceedings of the 32nd ACM International Conference on Multimedia},
  pages     = {6617--6626},
  year      = {2024}
}

@inproceedings{tang2025more,
  title     = {More text, less point: Towards 3d data-efficient point-language understanding},
  author    = {Tang, Yuan and Han, Xu and Li, Xianzhi and Yu, Qiao and Xu, Jinfeng and Hao, Yixue and Hu, Long and Chen, Min},
  booktitle = {Proceedings of the AAAI Conference on Artificial Intelligence},
  volume    = {39},
  number    = {7},
  pages     = {7284--7292},
  year      = {2025}
}

@inproceedings{xu2024pointllm,
  title        = {Pointllm: Empowering large language models to understand point clouds},
  author       = {Xu, Runsen and Wang, Xiaolong and Wang, Tai and Chen, Yilun and Pang, Jiangmiao and Lin, Dahua},
  booktitle    = {European Conference on Computer Vision},
  pages        = {131--147},
  year         = {2024},
  organization = {Springer}
}

@inproceedings{wang2025pointlora,
  title        = {Pointlora: Low-rank adaptation with token selection for point cloud learning},
  author       = {Wang, Song and Liu, Xiaolu and Kong, Lingdong and Xu, Jianyun and Hu, Chunyong and Fang, Gongfan and Li, Wentong and Zhu, Jianke and Wang, Xinchao},
  booktitle    = {2025 IEEE/CVF Conference on Computer Vision and Pattern Recognition (CVPR)},
  pages        = {6605--6615},
  year         = {2025},
  organization = {IEEE}
}

@inproceedings{qi2024shapellm,
  title        = {Shapellm: Universal 3d object understanding for embodied interaction},
  author       = {Qi, Zekun and Dong, Runpei and Zhang, Shaochen and Geng, Haoran and Han, Chunrui and Ge, Zheng and Yi, Li and Ma, Kaisheng},
  booktitle    = {European Conference on Computer Vision},
  pages        = {214--238},
  year         = {2024},
  organization = {Springer}
}

@inproceedings{miyai2024unsolvable,
  title     = {Unsolvable Problem Detection for Vision Language Models},
  author    = {Miyai, Atsuyuki and Yang, Jingkang and Zhang, Jingyang and Ming, Yifei and Yu, Qing and Irie, Go and Li, Yixuan and Li, Hai and Liu, Ziwei and Aizawa, Kiyoharu},
  booktitle = {ICLR 2024 Workshop on Reliable and Responsible Foundation Models},
  year      = {2024}
}

@inproceedings{miyai2025unsolvable,
  title     = {Unsolvable problem detection: Robust understanding evaluation for large multimodal models},
  author    = {Miyai, Atsuyuki and Yang, Jingkang and Zhang, Jingyang and Ming, Yifei and Yu, Qing and Irie, Go and Li, Yixuan and Li, Hai Helen and Liu, Ziwei and Aizawa, Kiyoharu},
  booktitle = {Proceedings of the 63rd Annual Meeting of the Association for Computational Linguistics (Volume 1: Long Papers)},
  pages     = {6497--6540},
  year      = {2025}
}

@inproceedings{vardi2026clip,
  title        = {Clip-up: Clip-based unanswerable problem detection for visual question answering},
  author       = {Vardi, Ben and Nir, Oron and Shamir, Ariel},
  booktitle    = {2026 IEEE/CVF Winter Conference on Applications of Computer Vision (WACV)},
  pages        = {5898--5908},
  year         = {2026},
  organization = {IEEE}
}

@article{davidov2026knowing,
  title   = {Knowing When to Quit: A Principled Framework for Dynamic Abstention in LLM Reasoning},
  author  = {Davidov, Hen and Cohen, Nachshon and Kalinsky, Oren and Fairstein, Yaron and Kushilevitz, Guy and Yazdi, Ram and Rebeschini, Patrick},
  journal = {arXiv preprint arXiv:2604.18419},
  year    = {2026}
}

@article{madhusudhan2026knowing,
  title   = {Knowing When Not to Answer: Evaluating Abstention in Multimodal Reasoning Systems},
  author  = {Madhusudhan, Nishanth and Yadav, Vikas and Lacoste, Alexandre},
  journal = {arXiv preprint arXiv:2604.14799},
  year    = {2026}
}

@inproceedings{wu2026robots,
  title     = {When Robots Should Say''I Don't Know'': Benchmarking Abstention in Embodied Question Answering},
  author    = {Wu, Tao and Zhou, Chuhao and Zhao, Guangyu and Cao, Haozhi and Pu, Yewen and Yang, Jianfei},
  booktitle = {Proceedings of the IEEE/CVF Conference on Computer Vision and Pattern Recognition},
  pages     = {15266--15275},
  year      = {2026}
}

@article{hong20233d,
  title   = {3d-llm: Injecting the 3d world into large language models},
  author  = {Hong, Yining and Zhen, Haoyu and Chen, Peihao and Zheng, Shuhong and Du, Yilun and Chen, Zhenfang and Gan, Chuang},
  journal = {Advances in Neural Information Processing Systems},
  volume  = {36},
  pages   = {20482--20494},
  year    = {2023}
}

@inproceedings{chen2024ll3da,
  title        = {Ll3da: Visual interactive instruction tuning for omni-3d understanding, reasoning, and planning},
  author       = {Chen, Sijin and Chen, Xin and Zhang, Chi and Li, Mingsheng and Yu, Gang and Fei, Hao and Zhu, Hongyuan and Fan, Jiayuan and Chen, Tao},
  booktitle    = {2024 IEEE/CVF Conference on Computer Vision and Pattern Recognition (CVPR)},
  pages        = {26418--26428},
  year         = {2024},
  organization = {IEEE}
}

@article{wang2023chat,
  title   = {Chat-3d: Data-efficiently tuning large language model for universal dialogue of 3d scenes},
  author  = {Wang, Zehan and Huang, Haifeng and Zhao, Yang and Zhang, Ziang and Zhao, Zhou},
  journal = {arXiv preprint arXiv:2308.08769},
  year    = {2023}
}

@article{zhu2024crops3d,
  title     = {Crops3D: a diverse 3D crop dataset for realistic perception and segmentation toward agricultural applications},
  author    = {Zhu, Jianzhong and Zhai, Ruifang and Ren, He and Xie, Kai and Du, Aobo and He, Xinwei and Cui, Chenxi and Wang, Yinghua and Ye, Junli and Wang, Jiashi and others},
  journal   = {Scientific Data},
  volume    = {11},
  number    = {1},
  pages     = {1438},
  year      = {2024},
  publisher = {Nature Publishing Group UK, London}
}

@inproceedings{fu20213d,
  title        = {3d-front: 3d furnished rooms with layouts and semantics},
  author       = {Fu, Huan and Cai, Bowen and Gao, Lin and Zhang, Ling-Xiao and Wang, Jiaming and Li, Cao and Zeng, Qixun and Sun, Chengyue and Jia, Rongfei and Zhao, Binqiang and others},
  booktitle    = {2021 IEEE/CVF International Conference on Computer Vision (ICCV)},
  pages        = {10913--10922},
  year         = {2021},
  organization = {IEEE}
}

@inproceedings{muragodmath2026grocerywild500,
  title     = {GroceryWild500: Benchmarking Novel View Synthesis in Realistic Grocery Store Scenes},
  author    = {Muragodmath, Shreyas M and Elgin, Michael and Sheshappanavar, Shivanand Venkanna},
  booktitle = {Proceedings of the IEEE/CVF Conference on Computer Vision and Pattern Recognition},
  pages     = {9539--9548},
  year      = {2026}
}

@inproceedings{deitke2023objaverse,
  title     = {Objaverse: A universe of annotated 3d objects},
  author    = {Deitke, Matt and Schwenk, Dustin and Salvador, Jordi and Weihs, Luca and Michel, Oscar and VanderBilt, Eli and Schmidt, Ludwig and Ehsani, Kiana and Kembhavi, Aniruddha and Farhadi, Ali},
  booktitle = {Proceedings of the IEEE/CVF conference on computer vision and pattern recognition},
  pages     = {13142--13153},
  year      = {2023}
}

@inproceedings{li2023blip,
  title        = {Blip-2: Bootstrapping language-image pre-training with frozen image encoders and large language models},
  author       = {Li, Junnan and Li, Dongxu and Savarese, Silvio and Hoi, Steven},
  booktitle    = {International conference on machine learning},
  pages        = {19730--19742},
  year         = {2023},
  organization = {PmLR}
}

@article{javaheripi2023phi,
  title   = {Phi-2: The surprising power of small language models},
  author  = {Javaheripi, Mojan and Bubeck, S{\'e}bastien and Abdin, Marah and Aneja, Jyoti and Bubeck, Sebastien and Mendes, Caio C{\'e}sar Teodoro and Chen, Weizhu and Del Giorno, Allie and Eldan, Ronen and Gopi, Sivakanth and others},
  journal = {Microsoft Research Blog},
  volume  = {1},
  number  = {3},
  pages   = {3},
  year    = {2023}
}

@inproceedings{zhou2024uni3d,
  title     = {Uni3d: Exploring unified 3d representation at scale},
  author    = {Zhou, Junsheng and Wang, Jinsheng and Ma, Baorui and Liu, Yu-Shen and Huang, Tiejun and Wang, Xinlong},
  booktitle = {International Conference on Learning Representations},
  volume    = {2024},
  pages     = {46766--46782},
  year      = {2024}
}

@misc{noauthor_introducing_2026,
  title    = {Introducing gpt-oss},
  url      = {https://openai.com/index/introducing-gpt-oss/},
  language = {en-US},
  urldate  = {2026-08-03},
  month    = jul,
  year     = {2026},
}

@article{abdin_phi-3_2024,
  title      = {Phi-3 Technical Report: A Highly Capable Language Model Locally on Your Phone},
  shorttitle = {Phi-3 Technical Report},
  url        = {https://www.microsoft.com/en-us/research/publication/phi-3-technical-report-a-highly-capable-language-model-locally-on-your-phone/},
  urldate    = {2026-08-24},
  author     = {Abdin, Marah I. and others},
  month      = aug,
  year       = {2024},
}

@inproceedings{elgin2026unsolvable,
  title={Unsolvable Problem Detection and Trustworthy Reasoning in 3D-LLMs},
  author={Elgin, Michael and Sheshappanavar, Shivanand Venkanna},
  booktitle={International Conference on Pattern Recognition},
  pages={674--688},
  year={2026},
  organization={Springer}
}
}

\clearpage
\maketitlesupplementary
\section{Supplementary material}
\label{sec:suppl}

This supplement records the head widths, training settings, evaluation procedure, compute, licenses, the Crops3D comparison of human answers with one model row, and the standard abstain rate for each model cell. The main paper reports standard items and the four unsolvable base families.

\section{Head training}
\label{sec:suppl_recipe}

The hidden width is 512, with 4 attention heads and a dropout of 0.1. The last bias is initialized toward answering, so the default is to generate. The module has 37M parameters on MiniGPT-3D (token dimension 2560) and 52M on GreenPLM (dimension 3072). Most of that count is the full-width query projection and the attention maps, so the head is small compared to the frozen 2.7B/3.8B language model, not a tiny MLP. MiniGPT-3D uses the tokenizer attention mask for $m$. GreenPLM training batches pad the question, so pad embeddings enter $q_{\mathrm{mean}}$; inference uses batch size 1. The shared architecture is \cref{sec:setup}.

Label smoothing is $0.02$. Row counts in the combined packs: Crops3D $823$ answer / $9053$ abstain; GIW529 $378$ / $4158$; 3D-FRONT $8971$ / $98681$ (train scenes times twelve). Each run consists of five passes of 1500 steps at a batch size of 8 (resampled; not five full data epochs). Both models use a class-balanced sampler and unweighted cross-entropy. MiniGPT-3D uses AMP and a warmup-cosine schedule from $10^{-4}$ to $10^{-5}$. GreenPLM uses constant AdamW in fp32. The trained MiniGPT-3D checkpoint is the combined-pack stage chain, not a continuation of the released stage-3 and stage-4 weights. The released MiniGPT-3D checkpoint is loaded as the stage-3 weights followed by the stage-4 weights. The released GreenPLM checkpoint is its published stage-3 checkpoint. The test sets those heads are scored on have $n{=}357$ (Crops3D), $n{=}151$ (GIW529), and $n{=}2993$ (3D-FRONT).

\begin{table}[b]
\centering
\caption{Head training. One A100 40GB. Backbone frozen. $\tau{=}0.5$ at test. Refuse string: \refuse{}. Architecture and sampling are shared; the learning-rate schedule and the precision are not.}
\label{tab:hparams}
\scriptsize
\begin{tabularx}{\linewidth}{@{}lYY@{}}
\toprule
 & MiniGPT-3D & GreenPLM \\
\midrule
Head & Q-attn+MLP, $d{=}512$, 4 heads & same \\
Parameters & 37M (dim 2560) & 52M (dim 3072) \\
Dropout / label smoothing & 0.1 / 0.02 & same \\
Steps / batch / init lr & $5{\times}1500$ / 8 / $10^{-4}$ & same \\
LR / precision & warmup-cosine to $10^{-5}$, AMP & const.\ AdamW, fp32 \\
Sampling & class-balanced, unweighted CE & same \\
\bottomrule
\end{tabularx}
\end{table}

\section{Implementation details}
\label{sec:impldetail}

GreenPLM on Crops3D samples each answer with one beam and temperature 0.1, and draws an unseeded 8192-point subset when the cloud is larger. On the released row and the released+head row, the exact refuse string is absent on all 357 standard items. Across those items, 46 answers differ from the published file, and the judge flips 6 (4 false to true, 2 true to false), so 53.5 versus 54.1 is two sampled generations. The released gate writes the refuse string on 9, 10, 13, and 13 of the AAD, IASD, IVQD, and OE items.

The Crops3D trained+head row does not ask Phi-3 to write a new answer. A new generation from that checkpoint repeats tokens, and the same repetition happens with the head removed, so an item the head does not refuse keeps the published answer. The head abstains on 7 standard items and on 322, 337, 339, and 357 of the AAD, IASD, IVQD, and OE items. The judge scores all seven standard refusals false. Three had been true in the published file and four were already false, so standard moves from 51.5 to 50.7. The unsolvable families are 92.7, 96.4, 95.2, and 100.0.

Tables use $\tau{=}0.5$. \Cref{fig:tau} replays other thresholds for released MiniGPT-3D on Crops3D, GIW529, and 3D-FRONT. The table files store the final text, not the abstain probability, and a refusal means the language model never wrote an answer for that item, so those files cannot be re-thresholded. The replay encodes each cloud once and saves the abstain probability. A probability at or above $\tau$ is replaced by \refuse{}; every other item keeps its published no-head score. Clouds larger than 8192 points are cut to 2048 with a fixed seed. That cut is not the unseeded cut used when the tables were generated. Scores in the tables are one pass of gpt-oss-120b. A human scoring comparison of 100 items against that judge is reported under Metric in \cref{sec:protocol}.

GreenPLM head training encodes Uni3D and the projector in fp32. 3D-FRONT evaluation keeps that fp32 encode, and generation uses bf16. GIW529 head training encodes in fp32, and GIW529 evaluation encodes in bf16. MiniGPT-3D head training uses 8192-point clouds. At test, the inherited generation path subsamples clouds larger than 8192 points to 2048. With-head and no-head rows use that path, so they see the same clouds. No separate point-count condition was run.

\section{Standard abstention}
\label{sec:stdabs}

On a standard item the key is a real choice. \Cref{tab:stdabs} is the share of standard items whose response is exactly \refuse{}. Every such response in these files is scored false, so the rest of each standard miss is a non-refusal the judge marked false. A longer answer that contains the phrase is not counted.

\begin{table}[t]
\centering
\caption{Standard abstain rate (\%). Crops3D $n{=}357$. GIW529 $n{=}151$. On 3D-FRONT, MiniGPT-3D released and MiniGPT-3D trained use $n{=}2992$; the other 3D-FRONT rows use $n{=}2993$.}
\label{tab:stdabs}
\scriptsize
\begin{tabularx}{\linewidth}{@{}lYYY@{}}
\toprule
Method & Crops3D & GIW529 & 3D-FRONT \\
\midrule
MiniGPT-3D released & 0.0 & 0.0 & 0.0 \\
MiniGPT-3D released+head & 0.3 & 39.1 & 3.7 \\
MiniGPT-3D trained & 0.0 & 0.0 & 0.0 \\
MiniGPT-3D trained+head & 89.4 & 31.8 & 16.8 \\
\midrule
GreenPLM released & 0.0 & 0.0 & 0.0 \\
GreenPLM released+head & 0.0 & 9.3 & 6.2 \\
GreenPLM trained & 0.0 & 0.0 & 1.6 \\
GreenPLM trained+head & 2.0 & 4.0 & 19.0 \\
\bottomrule
\end{tabularx}
\end{table}

\section{Compute}
\label{sec:suppl_compute}

Head training and UPD inference ran on one NVIDIA A100-SXM4-40GB, with 8 CPU cores and about 80GB of RAM per job. Training the released and trained backbones is separate from this paper. Those checkpoints already existed.

\section{Reproducibility}
\label{sec:suppl_repro}

Each scored item is a dict with \texttt{prompt}, \texttt{response}, \texttt{correct\_answer}, and \texttt{score} $\in \{T,F\}$. An empty model string is always scored F. Crops3D human accuracies use the human answer strings released with UPD-3D, scored by gpt-oss-120b. GreenPLM UPD inference uses one beam and temperature 0.1. Random seeds are the scripts' defaults. Comparisons are a single run.

\end{document}